\documentclass[10pt,twocolumn,letterpaper]{article}

\usepackage[pagenumbers]{cvpr} 

\usepackage{xspace}
\newcommand{\sys}{FileMem\xspace}

\DeclareMathOperator*{\argmax}{arg\,max}

\usepackage{algorithm}
\usepackage{algpseudocode}

\usepackage{xstring}
\usepackage{multirow}
\usepackage{adjustbox}
\usepackage{colortbl}
\usepackage{enumitem}

\usepackage{amssymb, pifont}
\usepackage{textcomp}
\usepackage{tcolorbox}
\newcommand{\cmark}{\checkmark}

\tcbuselibrary{skins,breakable}

\definecolor{cvprblue}{rgb}{0.21,0.49,0.74}
\usepackage[pagebackref,breaklinks,colorlinks,allcolors=cvprblue]{hyperref}

\def\confName{CVPR}
\def\confYear{2027}
\input{filmbox_macros}
\title{FileMem: Remembering Personal Files at the Right Level of Detail}

\author{
Hoang-Nhat Nguyen$^{1}$ \quad Nguyen Bao Anh$^{2}$ \quad Chen Change Loy$^{1, 3}\thanks{Corresponding author.}$\\[1mm]
\normalsize$^{1}$S-Lab, Nanyang Technological University \quad $^{2}$Hanoi University of Science \quad $^{3}$Synvo AI\\[-1pt]
\normalsize \url{https://mossbee.github.io/projects/FileMem}
}

\begin{document}
\maketitle
\begin{abstract}
Personal file assistants must find and interpret evidence across documents, images, audio, and video. Reusable representations can reduce repeated processing, but a representation useful for retrieval may omit details needed to answer a particular question. We call this mismatch ``the level-of-detail gap'' and introduce \sys, a memory system that stores observations at multiple fidelities. For each required claim, \sys\ assesses whether an observation is eligible for the claim type and whether its content supports the claim. When evidence is insufficient, it inspects the relevant source region under a cost budget and retains reusable observations for later questions. On HippoCamp, \sys\ outperforms all evaluated research baselines in both file retrieval and answer accuracy on the factual-retention task, achieving 65.6 File F1 and 61.4\% accuracy with a Qwen3.8-27B backbone. Compared with the closed-source ChatGPT Desktop (GPT-5.2), it nearly doubles File F1 (65.6 vs.\ 35.3) with answer accuracy within 1.4 percentage points (61.4\% vs.\ 62.8\%). Compared with a memory baseline, full \sys\ reduces the unsupported-claim rate from 11.7\% to 4.9\%, and observation reuse reduces query-time perception wall time by 26.7\% on a media-heavy question sequence.
\end{abstract}
    
\begin{figure}[!t]
  \centering
  \includegraphics[width=0.9\columnwidth]{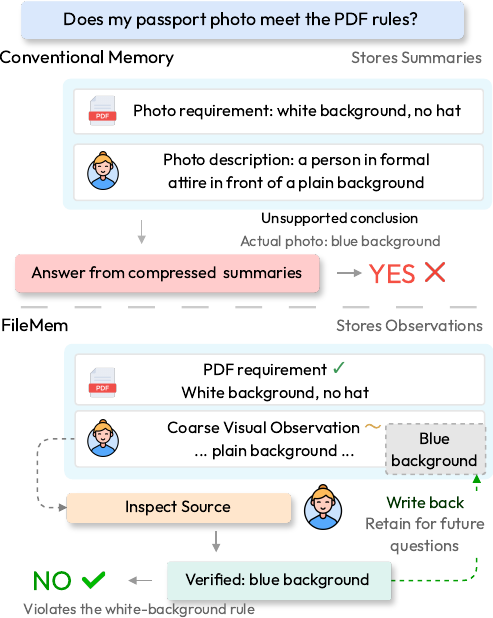}
  \caption{\textbf{Answering at the right level of detail.} A reusable representation can identify a relevant file while omitting a detail needed for a claim. \sys\ assesses the available observation and inspects the source when further evidence is required.}

  \label{fig:teaser}
\end{figure}

\section{Introduction}
\label{sec:intro}

Personal file assistants need to locate and combine evidence across documents, images, audio, and video~\cite{yang2026hippocamp, liu2026filegram, nguyen2026personal}. Some retrieval and memory systems address this by indexing file-derived representations, such as text, captions, or structured records, and retrieving them as context for answering~\cite{guo2025rag, xu2025amem, mem0, liu2026simplemem, fang2025lightmem, yan2025gam}. These reusable representations reduce repeated processing, but a representation useful for retrieval may omit the detail needed to answer a particular question~\cite{chen2026sprout, voila2026, modalityescalation2026}. Re-inspecting the source can recover the missing evidence, but repeatedly processing raw files is costly. The central challenge is therefore to reuse prior observations while determining when their evidence is sufficient and when the source must be examined again.

This accuracy-cost trade-off is evident on HippoCamp~\cite{yang2026hippocamp}, a benchmark for question answering over personal file collections. ChatGPT Desktop with GPT-5.2 achieves 62.8\% accuracy on factual-retention questions but often takes 10 to 15 minutes per question. HippoCamp's analysis further shows that retrieving relevant files does not reliably produce correct answers and identifies multimodal perception as a major source of errors across tasks. Effective memory therefore requires more than retrieving a relevant representation. It must assess whether that representation contains adequate evidence for the specific claim being made.

Consider an assistant asked whether a passport photo meets the requirements in a document (Figure~\ref{fig:teaser}). A stored caption describing a ``plain background'' may help retrieve
the photo, yet it cannot establish whether the background is white. Answering the question requires inspecting the original image for the missing visual attribute. Similar failures
arise when a document parse omits values in a complex table or when a sparse video caption loses the temporal order of events. We call this mismatch between the detail available in an observation and the detail required to support a
claim the \emph{level-of-detail gap}.

We introduce \sys, a memory system for personal file assistants that stores observations at different levels of detail. For each required claim, \sys\ checks whether an available observation is eligible for the claim type and whether its content supports the claim. When evidence is insufficient, the agent inspects the relevant source region at a higher fidelity, subject to a cost budget. Reusable observations are retained with their source and processing information for later questions. A lightweight catalog and deterministic parses initialize the memory, while coverage checks support questions over collections of files.

On HippoCamp, using Qwen3.8-27B as its backbone, \sys\ outperforms all evaluated research baselines, achieving 65.6 File F1 and 61.4\% answer accuracy on factual retention. It surpasses the strongest open-backbone baseline (ReAct with Qwen3.8-27B) by 22.2 points in File F1 and 32.7 percentage points in accuracy (and ReAct with Gemini-2.5-flash by 22.7 percentage points), and closes the gap to the closed-source ChatGPT Desktop (GPT-5.2): \sys\ nearly doubles its File F1 (65.6 vs.\ 35.3) with answer accuracy within 1.4 percentage points (61.4\% vs.\ 62.8\%). Compared with the memory baseline, full \sys\ reduces the unsupported-claim rate from 11.7\% to 4.9\%, and observation reuse reduces query-time perception wall time by 26.7\% on a media-heavy question sequence.

Our contributions are:
\begin{itemize}[leftmargin=*]
  \item We formulate the level-of-detail gap: a reusable file representation can be relevant to a question while lacking the information needed to support a particular claim.
  \item We propose \sys, a multi-fidelity observation memory that combines claim-type eligibility and claim-specific support checks with budgeted source inspection and reuse of observations.
  \item We evaluate on HippoCamp and demonstrate state-of-the-art results among the evaluated research baselines, with analyses of evidence support, escalation behavior, and lifecycle cost.
\end{itemize}

\section{Related Work}
\label{sec:related}

\noindent\textbf{Memory for Agents.}
Long-term memory has become a core component of language agents~\cite{hu2026agentmemorysurvey}. Early systems such as MemGPT~\cite{packer2023memgpt} and MemoryBank~\cite{zhong2024memorybank} organize hierarchical or timestamped stores for extended interaction. Subsequent work extracts and compresses conversational histories into persistent units~\cite{mem0, xu2025amem, liu2026simplemem, fang2025lightmem, memOS2025}, while Memory-R1~\cite{yan2025memoryr1} learns write and update decisions with reinforcement learning. A complementary line preserves raw history and constructs query-conditioned context only when needed, as in GAM~\cite{yan2025gam} and LazyMem~\cite{liu2026lazymem}.

Multimodal memory extends these ideas beyond text. MIRIX~\cite{wang2025mirix} organizes desktop interactions into typed memory stores, M3-Agent~\cite{long2025m3agent} builds entity-centered memory from video, and WorldMM~\cite{yeo2026worldmm} maintains textual and visual memories at multiple temporal scales. Recent systems further emphasize provenance-linked records and warn that stored content should not be treated as supported evidence by default~\cite{eywa2026, tiermem2026, he2026stored}. These methods motivate reusable representations, but their principal inputs remain conversational streams or single-modality media rather than heterogeneous personal file collections. \sys\ likewise retains observations linked to their sources, and focuses on whether a retrieved representation is eligible for the claim type required by a question.

\begin{figure*}[t]
\centering
\includegraphics[width=\textwidth]{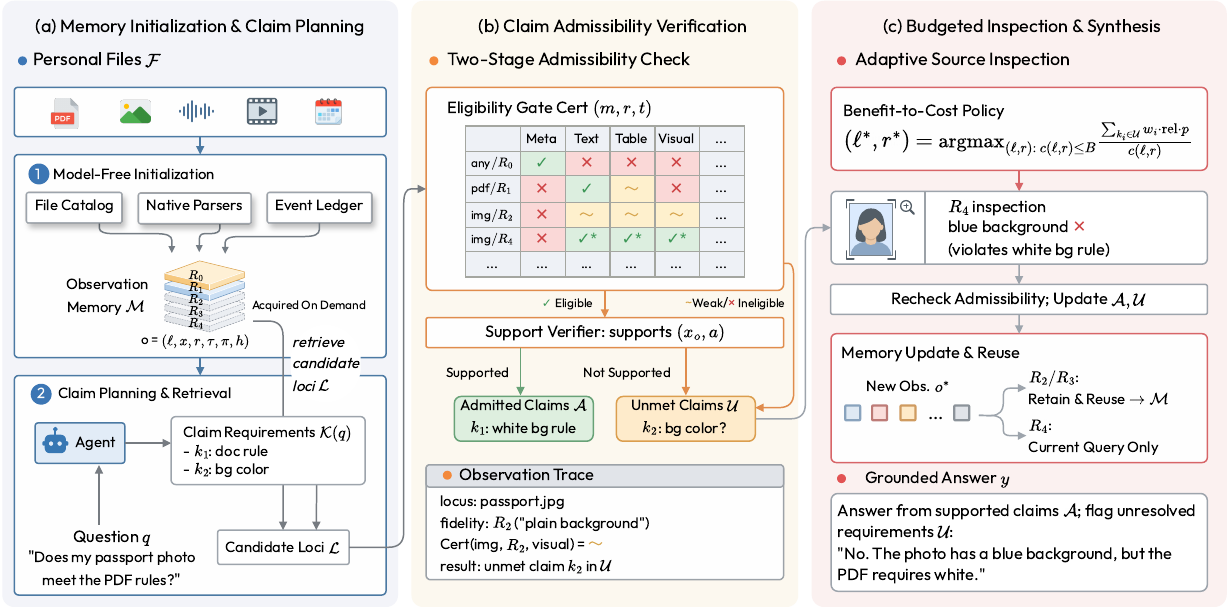}
\caption{\textbf{Overview of \sys.}
\textbf{(a) Memory Initialization \& Claim Planning:} \sys\ initializes multi-fidelity observation memory $\mathcal{M}$ ($R_0$--$R_4$) from personal files $\mathcal{F}$ via model-free catalog, native parser, and event ledger indexing, then decomposes question $q$ into typed claim requirements $\mathcal{K}(q)$ and retrieves candidate loci $\mathcal{L}$.
\textbf{(b) Claim Admissibility Verification:} Each claim passes a two-stage check combining the eligibility gate $\mathrm{Cert}(m,r,t)$ with support verification $\mathrm{supports}(x_o,a)$. In the running example, an $R_2$ caption (``plain background'') for \texttt{passport.jpg} is weak ($\sim$) for a visual color claim, leaving $k_2$ in the unmet set $\mathcal{U}$.
\textbf{(c) Budgeted Inspection \& Synthesis:} Unmet claims trigger benefit-to-cost source inspection (e.g., $R_4$ inspection reveals a blue background), reusable $R_2/R_3$ observations are written back to $\mathcal{M}$ while $R_4$ outputs are scoped to the triggering query only, and grounded answer $y$ is synthesized from $\mathcal{A}\cup\mathcal{U}$.}
\label{fig:overview}
\end{figure*}

\noindent\textbf{Personal Files, Multimodal Retrieval, and Adaptive Inspection.}
Personal-file agents must search and reason over device-scale multimodal collections. HippoCamp~\cite{yang2026hippocamp} evaluates this setting directly; related efforts study profiling from file-system traces~\cite{liu2026filegram}, index-free corpus search~\cite{salemi2026grepseek}, and long-term personal archives~\cite{nguyen2026personal, mei2026according, zhou2026memories}. Retrieval-augmented generation~\cite{Lewis2020RAG, asai2024selfrag} and graph-based retrieval such as HippoRAG~\cite{gutierrez2024hipporag} provide strong baselines for locating relevant content, while multimodal document indexers organize evidence across modalities and granularities~\cite{guo2025rag, yeo2026universalrag}. When retrieved context remains insufficient, long-document agents escalate inspection over sparse evidence~\cite{wei2026docatlas, liu2026resolving}.

For long video, hierarchical and adaptive memory systems revisit coarse representations at higher fidelity when needed. VideoARM~\cite{chen2026videoarm} combines coarse-to-fine tool use with hierarchical memory, WorldMM~\cite{yeo2026worldmm} selects between textual and visual stores, and Sprout~\cite{chen2026sprout} updates a temporal memory that persists across questions. Closely related budget-aware approaches select modality or fidelity under a cost objective~\cite{voila2026, modalityescalation2026}, and aggregate queries require structured extraction beyond top-$k$ retrieval~\cite{srag2025}.

These methods navigate multimodal evidence through retrieval hierarchies, tool use, or cost-aware escalation. \sys\ studies a related decision at the level of an individual claim: it uses observation fidelity and claim type to decide whether an existing representation is eligible and whether a source region warrants further inspection.

\noindent\textbf{Evidence Support and Verification.}
Evidence-grounded generation requires more than retrieving a relevant source. FActScore~\cite{min2023factscore} evaluates factual precision through atomic claims, and ALCE~\cite{gao2023alce} measures citation support. Self-RAG~\cite{asai2024selfrag} and VeriCite~\cite{vericite2025} check whether retrieved passages support generated statements. Related approaches formalize admissibility over provenance receipts~\cite{shukla2025pca} or use sufficiency and uncertainty estimates for selective retrieval~\cite{qiu2026sure}. These methods motivate claim-level assessment, but a support check over a representation must also account for information the representation may omit.

\sys\ separates two decisions: whether an observation's representation is eligible for a claim type, and whether its content supports the particular claim. If evidence is insufficient, the agent inspects the source at another fidelity before producing an answer. Ablations in Sec.~\ref{ssec:ablations} show that full \sys\ reduces the unsupported-claim rate from 11.7\% (memory baseline) to 4.9\%, while removing either eligibility (8.6\%) or support verification (17.0\%) degrades reliability.

\section{Method}
\label{sec:method}

\sys\ maintains observations of personal files at multiple levels of detail. It first builds a lightweight catalog and parses native file content without model calls. Given a question, it identifies the claims required for an answer and retrieves potentially relevant observations. Each observation is evaluated against two criteria: whether its representation is suitable for the claim type and whether its content supports the specific claim. If evidence remains insufficient, the agent inspects the relevant source region at a fidelity appropriate for the unresolved claim, subject to a budget, and repeats the check. Reusable observations are retained for subsequent questions. Figure~\ref{fig:overview} summarizes this process.

\subsection{Observation Memory}
\label{sec:notation}

Let $\mathcal{F}$ denote a collection of personal files and $q$ a question over this collection.
FileMem maintains an observation memory $\mathcal{M}$ and answers $q$ under a processing budget $B$.
A planner decomposes $q$ into a set of claim requirements
\begin{equation}
    \mathcal{K}(q) = \{k_i\}_{i=1}^{N},
    \label{eq:claim_requirements}
\end{equation}
where each $k_i$ specifies a claim type $t_i$, an evidence scope $s_i$, and an importance weight $w_i$.
A claim requirement may contain an unresolved value.
For example, ``determine the background color of the passport photo'' becomes an instantiated assertion only after the relevant evidence has been examined.
Let $\mathcal{A}$ denote the set of instantiated claims ultimately asserted in the answer.

A locus $\ell$ identifies an observable unit within a file, such as a page, image, table, or temporal segment, and $m(\ell)$ denotes its modality.
FileMem represents an observation as
\begin{equation}
    o = (\ell, x, r, \tau, \pi, h),
    \label{eq:observation}
\end{equation}
where $x$ is the extracted representation, $r$ is its fidelity, $\tau$ records claim-type eligibility, $\pi$ records the producer and any relevant prompt, and $h$ identifies the version of the source content.
The source locus and content hash provide provenance and allow stale observations to be detected when a file changes.

\vspace{0.1cm}
\noindent\textbf{Fidelity.} The available fidelities depend on the modality.
We denote the fidelity set for modality $m$ by $\mathcal{R}_m$.
Our implementation instantiates these sets using five observation regimes:
\begin{itemize}
    \setlength{\itemsep}{1pt}
    \setlength{\parskip}{0pt}
    \item $R_0$ records file-system metadata.
    \item $R_1$ deterministically parses native text and structured content.
    \item $R_2$ produces coarse query-agnostic perceptual representations.
    \item $R_3$ performs denser query-agnostic perception.
    \item $R_4$ inspects source content conditioned on the current question.
\end{itemize}
These regimes describe increasing inspection effort and specificity rather than a universal accuracy ordering.
Some modalities support only a subset of the regimes, and a representation produced at a more expensive fidelity can still be incomplete or incorrect. Examples are provided in the appendix.

\vspace{0.1cm}
\noindent\textbf{Claim-type eligibility.}
A certification table specifies whether a representation is eligible to support a claim type:
\begin{equation}
  \mathrm{Cert}(m,r,t)\in\{\cmark,\sim,\times\},
  \label{eq:cert}
\end{equation}
where $\cmark$ denotes an eligible representation, $\sim$ indicative (suggestive) evidence, and $\times$ ineligibility. For instance, a native table parse may be eligible for claims about its textual and numeric entries, while a generic image caption can be too coarse to establish a specific visual attribute. Dense query-agnostic perception ($R_3$) remains indicative ($\sim$) rather than eligible ($\cmark$), narrowing candidate regions without certifying fine-grained claims. By contrast, query-conditioned inspection ($R_4$) achieves query-scoped eligibility ($\cmark^*$) strictly for the claim and prompt recorded in $\pi$ that triggered the escalation, and is treated as at most indicative ($\sim$) for any other prompt or question. The corresponding labels are stored or resolved for the observation. The table concerns the suitability of a \emph{type of representation}; it does not establish that its content supports every claim of that type.

\subsection{Memory Initialization}
\label{sec:skeleton}

The initial memory is constructed through a model-free pass over the available corpus. A file catalog indexes paths and available metadata, while deterministic parsers recover native text and structured records as R0 and R1 observations. An event ledger organizes dated records by time, place, and subject when these fields can be extracted. The catalog and ledger provide inexpensive navigation and can support questions whose evidence is available in their records; richer perception is acquired when needed.

\subsection{Claim Admissibility}
\label{sec:certmem}

Given a question $q$, the agent constructs a plan $\mathcal{K}(q)$ of atomic claim requirements, each with a claim type $t_i$ and scope, and retrieves candidate loci and observations. An asserted claim must satisfy two conditions: its observation must be eligible for the claim type, and the observation's content must support the claim itself~\cite{min2023factscore, gao2023alce, vericite2025, he2026stored}. Formally, for the set $\mathcal{A}$ of asserted claims and observation memory $\mathcal{M}$,
\begin{equation}
\begin{split}
  \forall\, a \in \mathcal{A},\; \exists\, o \in \mathcal{M}:\quad
  & \mathrm{Cert}(m(o),r_o,t(a))=\cmark\;\land\\
  & \mathrm{supports}(x_o,a).
\end{split}
\label{eq:admissible}
\end{equation}
For example, even if an image observation is eligible for a visual claim, it must contain evidence about the particular attribute being asserted. Conversely, a caption that says only ``plain background'' does not establish that the background is white. When $r_o = R_4$, eligibility ($\cmark^*$) is satisfied only if the prompt provenance $\pi$ of $o$ matches the escalation query for $a$; otherwise $o$ is treated as at most indicative ($\sim$). Equation~\ref{eq:admissible} governs atomic source claims; multi-source conclusions such as cross-file comparisons and set reductions (Sec.~\ref{sec:setcert}) combine multiple admitted atomic findings with their derivation provenance.

Eligibility is determined by the certification policy; claim-specific support is assessed separately against the observation and its provenance. This separation prevents a type-level label from being treated as proof of a particular statement. A support assessment can itself be fallible. When a claim lacks adequate support, the agent may acquire additional evidence, explicitly qualify the claim as uncertain, or omit it. The answer-generation policy applies the admissibility check to all factual assertions in the answer, including negated claims; unresolved requirements are explicitly marked as uncertain or omitted.

\subsection{Adaptive Source Inspection}
\label{sec:escalation}

When existing observations do not resolve all required claims, \sys\ considers inspection actions over candidate loci. Each action selects a locus $\ell$ and an applicable fidelity $r$; the action may parse native content, obtain a query-agnostic perceptual representation, or inspect source media with the question. Inspired by budget-aware fidelity selection in multimodal QA~\cite{voila2026, modalityescalation2026}, the agent prioritizes actions by a greedy benefit-to-cost score:
\begin{equation}
  (\ell^*,r^*)=\argmax_{(\ell,r):\,c(\ell,r)\le B}
  \frac{\sum_{k_i\in U} w_i\,\mathrm{rel}(\ell,k_i)\,p(m(\ell),r,t_i)}{c(\ell,r)}.
  \label{eq:escalation}
\end{equation}
Here $U$ is the set of unmet claims, $B$ is the remaining budget, $\mathrm{rel}(\ell,k_i)$ estimates retrieval relevance, $p(m,r,t)$ summarizes empirical certification reliability for a representation and claim type, and $c(\ell,r)$ estimates the cost of the action. The weights $w_i$ represent claim importance. This score is a heuristic: representation-level reliability is not itself the probability that an action will reveal the missing evidence.

After executing an action, the agent registers the resulting observation, updates the remaining budget, and reassesses the unmet claims. The loop stops when the required claims have adequate support, no feasible action remains, or the budget is exhausted. The final answer distinguishes supported findings from unresolved claims.

\subsection{Memory Update and Reuse}
\label{sec:memory_update}

Query-agnostic observations acquired during inspection can be retained and retrieved for future questions. Each reuse is evaluated against the new claim: eligibility for a claim type does not imply that the observation contains the detail requested by every question of that type. For example, an observation about an image's background may be useful for another background question without establishing whether the subject wears glasses. Source-version and provenance information link reusable observations to the content that produced them.

Question-conditioned inspection has a narrower scope. Its result depends on the question or prompt and is not treated as a general-purpose representation without preserving that dependency and checking compatibility. In the experiments reported here, R4 outputs are not reused across questions.

\subsection{Set Coverage}
\label{sec:setcert}

Some questions require an aggregate over a scoped collection rather than a few retrieved files. For such questions, \sys\ defines candidate sets using catalog and ledger constraints, tracks exclusions and ambiguous boundaries, and extracts required fields from candidate observations before computing a reduction. Source links allow the result to be traced to its operands. A set whose boundaries or member evidence cannot be established is reported as incomplete. Subject checks help distinguish records about the user from those about other entities.
\section{Experiments}
\label{sec:experiments}

\subsection{Experimental Setup}
\label{ssec:benchmark}
\paragraph{Benchmark and metrics.}
We evaluate \sys\ on HippoCamp~\cite{yang2026hippocamp}, a personal-file question-answering benchmark covering documents, images, audio, video, calendars, and emails. Its 581 questions span three user profiles (Bei, Adam, and Victoria) and two task types: \emph{factual retention}, which requires recovering file-grounded facts, and \emph{profiling}, which requires synthesizing information about the user across files and time.

Following HippoCamp, we report file-level F1 (File F1), which measures overlap with annotated supporting files, and answer accuracy (Acc), which evaluates answer correctness; Overall scores are unweighted (macro) averages across the three profiles. For ablations, we additionally report the unsupported-claim rate (UCR), the fraction of asserted factual claims without supporting evidence, and supported claim recall, the fraction of reference claims answered with support.

\paragraph{Implementation.}
\sys\ uses Qwen3.8-27B~\cite{qwen38} as its perception and reasoning backbone unless otherwise specified. Memory initialization, retrieval, and escalation run on an A800 GPU.

\paragraph{Baselines.}
We compare against three families of methods evaluated in HippoCamp~\cite{yang2026hippocamp}: (1)~\emph{RAG methods}: Standard RAG~\cite{Lewis2020RAG} and Self-RAG~\cite{asai2024selfrag}; (2)~\emph{search agents}: ReAct~\cite{Yao2023ReAct} with Qwen3.8-27B and Gemini-2.5-flash~\cite{Comanici2025Gemini25}, and Search-R1~\cite{Jin2025SearchR1}; (3)~\emph{memory methods} with partial ingestion: LightMem~\cite{fang2025lightmem}, SimpleMem~\cite{liu2026simplemem}, and MemOS~\cite{memOS2025}. We also include the closed-source ChatGPT Desktop with GPT-5.2~\cite{openai2025gpt52systemcard} and GPT-6.1~Sol~\cite{openai2026gpt61sol} as reference points representing frontier commercial systems with proprietary backbones and tooling. The research-baseline and hosted-system results in Table~\ref{tab:main} are from~\cite{yang2026hippocamp}.

\definecolor{blueheader}{HTML}{EBF3FA}
\definecolor{bluegroup}{HTML}{F4F8FC}
\definecolor{bluerow}{HTML}{D9E9F9}
\definecolor{bluepeak}{HTML}{0B5394}
\definecolor{grayref}{HTML}{F2F3F5}

\newcommand{\beatgpt}{\textsuperscript{\textcolor{bluepeak}{$\blacktriangle$}}}

\begin{table*}[t]
\caption{\textbf{Main results on HippoCamp.} We report File F1 and answer accuracy (Acc, \%) for profiling and factual retention across three user profiles.
\sys\ uses a Qwen3.8-27B backbone and achieves SOTA across all metrics among evaluated research baselines (\textbf{bold}: best, \underline{underline}: second best).
Closed-source frontier systems (GPT-5.2, GPT-6.1~Sol) are shown at the top in gray as reference points;
\textcolor{bluepeak}{$\blacktriangle$} indicates metrics where \sys\ outperforms ChatGPT Desktop (GPT-5.2).}
\label{tab:main}
\centering
\small
\setlength{\tabcolsep}{4.4pt}
\renewcommand{\arraystretch}{1.15}
\begin{adjustbox}{max width=\textwidth}
\begin{tabular}{@{}l cccccccc @{\hspace{12pt}} cccccccc@{}}
\toprule
\rowcolor{blueheader}
& \multicolumn{8}{c}{\textbf{Profiling}} 
& \multicolumn{8}{c}{\textbf{Factual Retention}} \\
\cmidrule(lr){2-9} \cmidrule(lr){10-17}
\rowcolor{blueheader}
& \multicolumn{2}{c}{(a) Bei} & \multicolumn{2}{c}{(b) Adam} & \multicolumn{2}{c}{(c) Victoria} & \multicolumn{2}{c}{\textbf{Overall}}
& \multicolumn{2}{c}{(a) Bei} & \multicolumn{2}{c}{(b) Adam} & \multicolumn{2}{c}{(c) Victoria} & \multicolumn{2}{c}{\textbf{Overall}} \\
\cmidrule(lr){2-3} \cmidrule(lr){4-5} \cmidrule(lr){6-7} \cmidrule(lr){8-9}
\cmidrule(lr){10-11} \cmidrule(lr){12-13} \cmidrule(lr){14-15} \cmidrule(lr){16-17}
\rowcolor{blueheader}
\multirow{-3}{*}{\textbf{Method}}
& F1 & Acc & F1 & Acc & F1 & Acc & F1 & Acc
& F1 & Acc & F1 & Acc & F1 & Acc & F1 & Acc \\
\midrule

\rowcolor{grayref}
\multicolumn{17}{@{}l}{\textit{\textbf{Closed-Source Systems (Proprietary Reference)}}} \\
\rowcolor{grayref}
\textcolor{black!75}{ChatGPT Desktop (GPT-5.2)~\cite{openai2025gpt52systemcard}}
& \textcolor{black!75}{23.8} & \textcolor{black!75}{35.0} & \textcolor{black!75}{22.7} & \textcolor{black!75}{55.0} & \textcolor{black!75}{16.7} & \textcolor{black!75}{55.0} & \textcolor{black!75}{21.0} & \textcolor{black!75}{48.3}
& \textcolor{black!75}{20.4} & \textcolor{black!75}{31.2} & \textcolor{black!75}{56.2} & \textcolor{black!75}{90.3} & \textcolor{black!75}{29.3} & \textcolor{black!75}{67.0} & \textcolor{black!75}{35.3} & \textcolor{black!75}{62.8} \\
\rowcolor{grayref}
\textcolor{black!75}{ChatGPT Desktop (GPT-6.1 Sol)~\cite{openai2026gpt61sol}}
& \textcolor{black!75}{37.9} & \textcolor{black!75}{35.0} & \textcolor{black!75}{34.3} & \textcolor{black!75}{30.0} & \textcolor{black!75}{42.6} & \textcolor{black!75}{50.0} & \textcolor{black!75}{38.2} & \textcolor{black!75}{38.3}
& \textcolor{black!75}{74.3} & \textcolor{black!75}{70.7} & \textcolor{black!75}{91.4} & \textcolor{black!75}{84.5} & \textcolor{black!75}{77.9} & \textcolor{black!75}{74.4} & \textcolor{black!75}{81.2} & \textcolor{black!75}{76.5} \\
\midrule

\rowcolor{bluegroup}
\multicolumn{17}{@{}l}{\textit{\textbf{RAG Methods}}} \\
Standard RAG~\cite{Lewis2020RAG}
& 13.7 & \underline{10.0} & 20.8 & \textbf{35.0} & \underline{20.6} & \textbf{35.0} & 18.4 & \underline{26.7}
& 29.7 & 24.2 & 39.7 & 42.7 & 20.5 & 23.6 & 30.0 & 30.2 \\
Self-RAG~\cite{asai2024selfrag}
& 13.8 & 5.0 & 16.0 & \underline{25.0} & 15.9 & 0.0 & 15.2 & 10.0
& 33.9 & 26.1 & 41.5 & 38.8 & 20.2 & 17.7 & 31.9 & 27.5 \\
\midrule

\rowcolor{bluegroup}
\multicolumn{17}{@{}l}{\textit{\textbf{Search Agent Methods}}} \\
ReAct~\cite{Yao2023ReAct} (Qwen3.8-27B)
& 7.8 & 10.0 & 21.3 & \underline{25.0} & 12.8 & 10.0 & 14.0 & 15.0
& 40.8 & 24.8 & \underline{62.3} & 39.2 & \underline{27.2} & 22.1 & \underline{43.4} & 28.7 \\
ReAct~\cite{Yao2023ReAct} (Gemini-2.5-flash)
& 13.7 & \underline{10.0} & \underline{21.4} & \underline{25.0} & 20.5 & \underline{25.0} & \underline{18.5} & 20.0
& 26.9 & 24.2 & 35.7 & \underline{55.3} & 17.0 & \underline{36.4} & 26.5 & \underline{38.7} \\
Search-R1~\cite{Jin2025SearchR1}
& 6.6 & 0.0 & 16.5 & 15.0 & 9.4 & 0.0 & 10.8 & 5.0
& 38.7 & 23.7 & 58.0 & 28.2 & 26.4 & 24.1 & 41.0 & 25.3 \\
\midrule\midrule

\rowcolor{bluegroup}
\multicolumn{17}{@{}l}{\textit{\textbf{Memory Methods}}} \\
LightMem~\cite{fang2025lightmem}
& 10.5 & 5.0 & 6.9 & 10.0 & 13.7 & 5.0 & 10.4 & 6.7
& \underline{43.0} & \underline{28.8} & 45.3 & 32.9 & 21.4 & 22.9 & 36.6 & 28.2 \\
SimpleMem~\cite{liu2026simplemem}
& \underline{14.1} & 0.0 & 18.2 & 15.0 & 20.5 & 10.0 & 17.6 & 8.3
& 32.2 & 16.3 & 34.8 & 25.8 & 17.8 & 20.2 & 28.3 & 20.8 \\
MemOS~\cite{memOS2025}
& 2.4 & 0.0 & 3.4 & 0.0 & 3.0 & 0.0 & 2.9 & 0.0
& 11.7 & 3.7 & 10.9 & 1.0 & 5.7 & 2.0 & 9.4 & 2.2 \\
\midrule

\rowcolor{bluerow}
\textbf{\sys\ (Ours - Qwen 3.8-27B)}
& \textbf{22.2} & \textbf{30.0} & \textbf{31.3}\beatgpt & \textbf{35.0} & \textbf{20.8}\beatgpt & \textbf{35.0} & \textbf{24.8}\beatgpt & \textbf{33.3}
& \textbf{48.1}\beatgpt & \textbf{41.9}\beatgpt & \textbf{86.5}\beatgpt & \textbf{79.6} & \textbf{62.1}\beatgpt & \textbf{62.6} & \textbf{65.6}\beatgpt & \textbf{61.4} \\
\bottomrule
\end{tabular}
\end{adjustbox}
\end{table*}

\subsection{Main Results}
\label{ssec:main_results}
\paragraph{Factual retention.}
\sys\ achieves 65.6 File F1 and 61.4\% answer accuracy (Table~\ref{tab:main}), outperforming the research baselines in Table~\ref{tab:main} by a large margin. The best File F1 among these baselines is ReAct with Qwen3.8-27B at 43.4, and the best accuracy is ReAct with Gemini-2.5-flash at 38.7\%. \sys\ exceeds the best baseline File F1 by 22.2 points and the best baseline answer accuracy by 22.7 percentage points. Among the memory methods in Table~\ref{tab:main}, the strongest (LightMem) achieves 36.6 F1 and 28.2\% accuracy, and \sys\ improves File F1 from 36.6 to 65.6 and more than doubles answer accuracy.

\sys\ also closes the gap to closed-source commercial systems. Compared with ChatGPT Desktop (GPT-5.2), \sys\ nearly doubles File F1 (65.6 vs.\ 35.3) with answer accuracy within 1.4 percentage points (61.4\% vs.\ 62.8\%), despite using a 27B open-source backbone against a proprietary frontier model. ChatGPT Desktop with GPT-6.1~Sol achieves 81.2 File F1 and 76.5\% accuracy, the strongest factual-retention result among the evaluated systems.

\paragraph{Profiling.}
\sys\ reaches 24.8 File F1 and 33.3\% accuracy on profiling, achieving the highest File F1 among the research baselines in Table~\ref{tab:main} (the next best is ReAct with Gemini-2.5-flash at 18.5). Profiling is fundamentally harder than factual retention: as HippoCamp's analysis shows, it requires ``weak-signal aggregation across temporally extended traces, referent disambiguation among co-occurring entities, and longitudinal abstraction into stable user-level patterns''~\cite{yang2026hippocamp}. This difficulty is not unique to \sys. In the reported results, GPT-6.1~Sol achieves 38.3\% profiling accuracy, \emph{lower} than GPT-5.2's 48.3\%, suggesting that cross-file synthesis and user-level abstraction remain important directions for improvement beyond what the evaluated systems provide.

\paragraph{Controlled ablations.}
To isolate the contribution of \sys's components from backbone effects, we compare against two systems using the same Qwen3.8-27B backbone: a generic agent (no memory) and a memory baseline with semantic refinement. The generic agent obtains 54.2 File F1 and 53.1\% accuracy on factual retention; the memory baseline reaches 58.0 File F1 and 55.8\% accuracy. \sys\ improves over the memory baseline by 7.6 F1 points and 5.6 percentage points, supporting the contribution of \sys's observation and inspection mechanisms under a shared backbone.

\subsection{Component Ablations}
\label{ssec:ablations}
Table~\ref{tab:ablation} examines claim-type eligibility, support verification, and escalation.

\begin{table}[t]
\centering\small
\caption{\textbf{Component ablations on factual retention.} Acc: answer accuracy, UCR: unsupported-claim rate, Recall: supported reference-claim recall, Cost: per-query cost in normalized units (combining tokens, verification, and inspection calls).}
\label{tab:ablation}
\setlength{\tabcolsep}{3pt}
\begin{tabular}{lrrrr}
\toprule
Variant & Acc$\uparrow$ & UCR$\downarrow$ & Recall$\uparrow$ & Cost$\downarrow$\\
\midrule
Full \sys & 61.4 & 4.9 & 75.1 & 0.94\\
Memory + semantic refinement & 55.8 & 11.7 & 69.6 & 1.01\\
No eligibility & 56.5 & 8.6 & 72.2 & 1.03\\
No support verifier & 55.2 & 17.0 & 75.8 & 0.82\\
No escalation & 43.2 & 3.9 & 48.1 & 0.55\\
Relevance-first selection & 56.3 & 7.8 & 70.2 & 0.95\\
\bottomrule
\end{tabular}
\end{table}

\paragraph{Eligibility and support.}
Compared with the memory baseline, full \sys\ improves accuracy from 55.8\% to 61.4\%, reduces UCR from 11.7\% to 4.9\%, and increases supported claim recall from 69.6\% to 75.1\%. Removing claim-type eligibility drops accuracy to 56.5\% and raises UCR to 8.6\%. Removing the support verifier raises UCR to 17.0\%, despite a slightly higher recall of 75.8\%. The two checks address complementary aspects: eligibility constrains the representation type, while support verification assesses the particular claim.

\paragraph{Escalation.}
Without escalation, accuracy drops from 61.4\% to 43.2\% and supported claim recall from 75.1\% to 48.1\%. UCR also decreases (3.9\%), illustrating the trade-off between avoiding unsupported assertions and recovering sufficient evidence. Relevance-first selection reaches 56.3\% accuracy at a cost of 0.95; \sys\ reaches 61.4\% at a cost of 0.94, showing that claim-driven action selection outperforms relevance-based selection at similar observed costs.

\subsection{Certification and Escalation Analysis}
\label{ssec:cert_analysis}

\begin{figure}[t]
\centering
\includegraphics[width=\columnwidth]{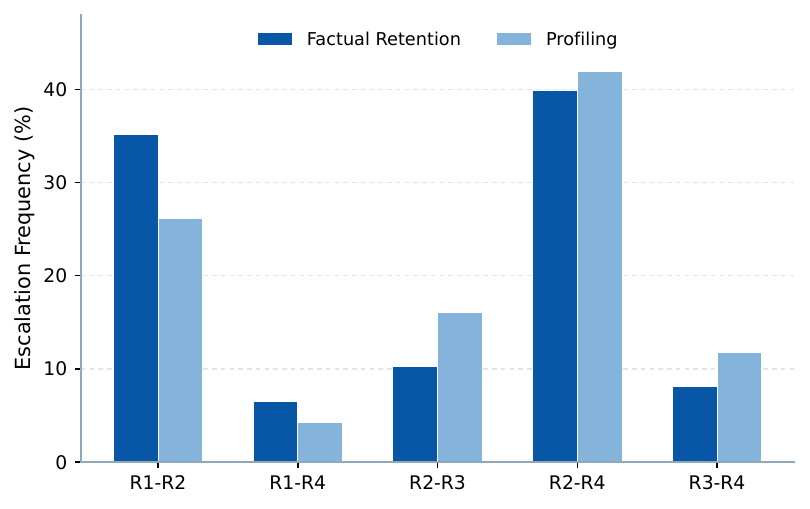}
\caption{\textbf{Escalation paths on HippoCamp.} R2 to R4 (query-conditioned inspection) is the dominant escalation for both task types. R3 (dense query-agnostic perception) is used less frequently, as the agent's greedy policy favors targeted R4 inspection for the current question.}
\label{fig:escalation}
\end{figure}

The certification matrix (Appendix~\ref{sec:supp_eligibility_impl}, Fig.~\ref{fig:cert}) shows a clear pattern: metadata (R0) and native parses (R1) can support text, numeric, and date claims when the relevant fields and structure are preserved, but are ineligible for visual, spatial, audio, and speaker claims. Dense query-agnostic perception (R3) remains indicative ($\sim$) across visual, text, and table claims (narrowing temporal context without certifying fine-grained assertions), whereas query-conditioned inspection (R4) achieves query-scoped eligibility ($\cmark^*$) across visual, text, and table claims for its applicable modalities, strictly for the prompt accompanying that escalation (remaining at most $\sim$ for other queries).

Figure~\ref{fig:escalation} reveals that the dominant escalation path is R2 to R4 for both factual retention (39.9\%) and profiling (41.9\%). The agent's greedy benefit-to-cost score (Eq.~\ref{eq:escalation}) naturally favors R4: query-conditioned inspection targets the specific claim, while R3 produces dense but untargeted observations. The R2-to-R3 transition is more frequent for profiling (16.0\%) than for factual retention (10.3\%), consistent with profiling's need for broader temporal context. The initial R1-to-R2 step remains frequent (35.2\% for factual retention, 26.1\% for profiling), as native parses often suffice for text claims but image and video content requires at least coarse perception. Observation reuse primarily comes from R2 observations, which are query-agnostic and cheap to produce; R4 results are question-specific and not reused.

\subsection{Lifecycle Cost and Reuse}
\label{ssec:lifecycle}
Observation reuse replaces repeated perception work (VLM, video, and document-parsing calls) but does not remove LLM reasoning or verification calls. We therefore isolate its effect on query-time perception wall time. Table~\ref{tab:cost} reports the measured perception wall time with and without observation reuse on all 235 HippoCamp Bei questions (215 factual retention and 20 profiling), run in benchmark order under the same policy and budget, starting with R0/R1 initialization and no query-acquired R2/R3 observations (one-time model-free R0/R1 initialization is excluded from query-time perception cost).

\begin{table}[t]
\centering\small
\caption{\textbf{Measured query-time perception cost on HippoCamp Bei (235 questions: 215 factual retention + 20 profiling, benchmark order).} Both settings are measured under the same policy and budget, excluding one-time model-free R0/R1 initialization. With reuse enabled, 172 query-agnostic observations are reused across 73 questions.}
\label{tab:cost}
\setlength{\tabcolsep}{4pt}
\begin{tabular}{lr}
\toprule
Setting & Perception time (h)\\
\midrule
\sys, reuse & 5.76\\
\sys, no reuse & 7.86\\
\midrule
Reduction & 26.7\%\\
\bottomrule
\end{tabular}
\end{table}

\begin{figure}[t]
\centering
\includegraphics[width=\columnwidth]{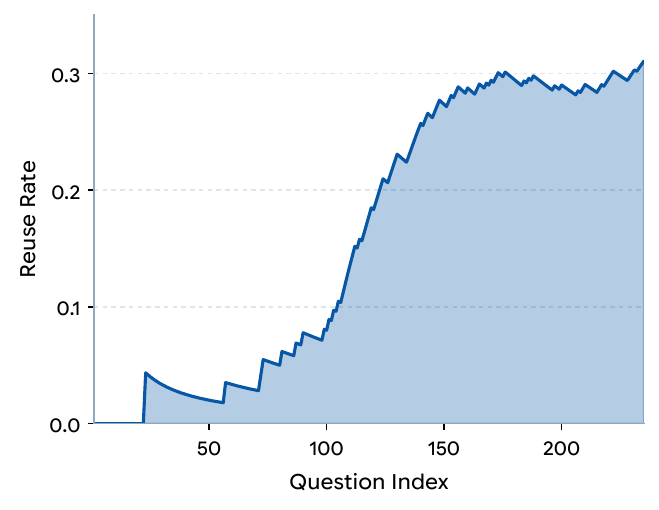}
\caption{\textbf{Observation reuse over a question sequence} (HippoCamp Bei, 235 questions, benchmark order, starting with R0/R1 initialization and no query-acquired R2/R3 observations). Cumulative share of questions that consume a query-agnostic R2/R3 observation written back by an earlier question.}
\label{fig:reuse}
\end{figure}

On Bei, reuse lowers measured query-time perception wall time by 26.7\% (2.10\,h saved; Table~\ref{tab:cost}). Because LLM calls dominate end-to-end per-question wall time (Table~\ref{tab:tokens}), this perception saving corresponds to roughly 9\% of total end-to-end processing time on Bei. Figure~\ref{fig:reuse} shows how often later questions draw on observations acquired earlier: over the 235 Bei questions, the cumulative reuse rate rises from zero to 31\% (73 questions consume at least one query-agnostic observation, e.g., a sparse video caption or a document parse, written back by a previous question). Reuse stays low while early questions touch disjoint sources and grows once later questions revisit media that earlier questions already inspected. Adam and Victoria show almost no reuse (0 and 2 questions), since few of their questions require media perception.

\subsection{Processing Cost Comparison}
\label{ssec:token_cost}

\begin{table}[t]
\centering\small
\caption{\textbf{End-to-end processing cost per query on factual retention (521 questions across Bei, Adam, and Victoria).} Mean input/output tokens, end-to-end query wall time (LLM reasoning, support verification, and perception/tool calls; excluding one-time model-free R0/R1 initialization), and accuracy. ChatGPT Desktop values are estimated from HippoCamp~\cite{yang2026hippocamp}. \sys\ (full, with observation reuse) achieves comparable accuracy to GPT-5.2 with lower reported wall-clock time.}
\label{tab:tokens}
\setlength{\tabcolsep}{3pt}
\begin{tabular}{lrrrr}
\toprule
Method & Input & Output & Time & Acc \\
 & (K tok) & (K tok) & (min) & (\%) \\
\midrule
ReAct (Qwen3.8-27B) & 48 & 3.2 & 2.1 & 28.7 \\
Memory + refinement & 62 & 4.1 & 2.8 & 55.8 \\
\sys & 85 & 5.6 & 3.4 & 61.4 \\
\midrule
ChatGPT Desktop (GPT-5.2) & -- & -- & $\sim$12 & 62.8 \\
ChatGPT Desktop (GPT-6.1 Sol) & -- & -- & $\sim$8 & 76.5 \\
\bottomrule
\end{tabular}
\end{table}

Table~\ref{tab:tokens} reports mean end-to-end per-query processing costs across all 521 factual-retention questions on the three HippoCamp profiles (Bei, Adam, and Victoria). Full \sys\ (with observation reuse) processes $\sim$85K input tokens and $\sim$5.6K output tokens per query and completes each query in $\sim$3.4 minutes of end-to-end wall time (combining LLM reasoning, support verification, and perception/tool calls, excluding the one-time model-free R0/R1 initialization), approximately 28\% of the reported wall-clock time of ChatGPT Desktop (GPT-5.2), which requires $\sim$12 minutes per query. Unlike Table~\ref{tab:cost}, which isolates perception wall time on the media-heavy Bei profile, Table~\ref{tab:tokens} reflects total query-time cost across all three profiles, where LLM calls dominate. The open-source backbone (Qwen3.8-27B) enables local inference without external model API calls.

\subsection{Error Analysis}
\label{ssec:errors}

\begin{table}[t]
\centering\small
\caption{\textbf{Error analysis on factual retention.} Distribution of error types for incorrect answers.}
\label{tab:errors}
\setlength{\tabcolsep}{3pt}
\begin{tabular}{lrp{4.2cm}}
\toprule
Error Type & \% & Description \\
\midrule
Retrieval miss & 28.4 & Relevant file not retrieved \\
Insufficient fidelity & 22.1 & Correct file, observation lacks detail \\
Support misjudgment & 17.3 & Observation ambiguous but accepted \\
Budget exhaustion & 14.8 & Escalation stopped too early \\
Scope error & 9.7 & Set coverage missed files \\
Other & 7.7 & Parsing errors, stale observations \\
\bottomrule
\end{tabular}
\end{table}

Table~\ref{tab:errors} categorizes errors in incorrect factual-retention answers. Retrieval misses (28.4\%) remain the largest category, indicating that retrieval remains a major bottleneck in the current system. Insufficient fidelity (22.1\%) occurs when the correct file is found but the observation lacks the required detail, suggesting room for richer escalation paths. Support misjudgment (17.3\%) represents cases where the support check incorrectly accepts an ambiguous observation. Budget exhaustion (14.8\%) suggests evaluating whether additional inspection budget improves accuracy on complex multi-source questions.
\section{Conclusion}
\label{sec:conclusion}
We presented FileMem, a memory system for personal file assistants that stores observations at multiple fidelities and assesses their suitability as evidence for specific claim types. By separating claim-type eligibility from claim-specific support verification, \sys\ reduces the risk of treating coarse representations as support for fine-grained claims, while adaptive source inspection acquires additional detail only when needed. On HippoCamp, \sys\ with a Qwen3.8-27B backbone outperforms all evaluated research baselines on factual retention, achieving 65.6 File F1 and 61.4\% accuracy. Compared with the closed-source ChatGPT Desktop (GPT-5.2), it nearly doubles File F1 with answer accuracy within 1.4 percentage points. Ablations confirm that each component contributes: full \sys\ reduces the unsupported-claim rate from 11.7\% (memory baseline) to 4.9\%, escalation improves accuracy by 18.2 percentage points over the no-escalation variant, and observation reuse reduces query-time perception wall time by 26.7\% on a media-heavy question sequence (HippoCamp Bei). Profiling remains an open challenge for all methods, including frontier models, and future work will address cross-file synthesis and user-level abstraction.

{
    \small
    \bibliographystyle{ieeenat_fullname}
    \bibliography{main}
}

\clearpage
\maketitlesupplementary

\newcounter{sectiondisp}

\let\oldsection\section
\renewcommand{\section}[1]{
    \stepcounter{sectiondisp}
    \oldsection{#1}
}

\renewcommand{\thesection}{\Alph{sectiondisp}}

\section{Implementation Details}
\label{sec:supp_implementation}

\subsection{Skeleton Construction}
\label{sec:skeleton_details}
The file catalog records paths, modalities, sizes, timestamps, EXIF GPS, durations, page counts, and perceptual hashes when available. Paths and filenames are indexed for full-text search. Metadata-only questions can be answered without model calls; for example, edit status can be approximated by comparing creation and modification timestamps.

The event ledger expands calendar recurrence rules, records timestamped email events from message Date headers, and indexes dated CSV rows and dates in document headings. It records available places and normalizes email addresses, calendar attendees, and chat speaker labels as actors or entity candidates. The skeleton also stores PDF text layers, native DOCX/XLSX/PPTX content, email bodies, and CSV rows as R1 observations. Structured tables in XLSX, DOCX, and PPTX files can support claims about text, numbers, and table structure; native PDF table extracts are treated as indicative for numeric values. An unreliable text layer in a scanned PDF provides only weak text evidence and does not certify numeric content.

\subsection{Escalation and Memory Updates}
\label{sec:escalation_details}
Escalation paths depend on the modality. Documents proceed from native parsing to layout analysis of selected pages and, when needed, question-conditioned inspection of page images. Images proceed from whole-image captions to question-conditioned image inspection. Audio uses voice activity detection followed by speech recognition in chunks of at most 30 seconds. Video uses sparse captions and speech recognition, followed by dense captions of selected segments at 1 frame per second and, if needed, question-conditioned inspection of segment frames. Embedded images can be inspected independently of their containing document or slide.

The escalation score in Eq. \ref{eq:escalation} uses uniform claim weights by default. Costs are estimated in the relevant units, such as image tokens for a page or duration multiplied by the speech-recognition rate for audio. Candidate loci can be expanded through directory siblings, temporal neighbors, and file references. Query-agnostic R2 and R3 observations are written back to general memory; R4 observations retain their question and prompt provenance. The agent does not store its own reasoning or draft answers as observations. Before returning an answer, it validates source paths and traces numerical results to observations.

\subsection{Inference Algorithm}
\label{sec:supp_algorithm}
Algorithm~\ref{alg:filemem} summarizes the full \sys\ inference procedure. The agent first builds or loads the multi-fidelity observation memory, decomposes the question into typed claim requirements, and retrieves candidate loci. It then iterates: admissibility checks (eligibility + support), budgeted escalation when claims remain unmet, and memory write-back of reusable observations. The final answer asserts only supported claims and explicitly identifies unresolved requirements.

\begin{algorithm}[t]
\caption{FileMem inference for a question $q$}
\label{alg:filemem}
\begin{algorithmic}[1]
\small
\Require File collection $\mathcal{F}$, memory $\mathcal{M}$, budget $B$, certification table $\mathrm{Cert}$
\Ensure Answer $y$ with source-linked supported claims
\State Load $\mathcal{M}$, or initialize it from $\mathcal{F}$ if unavailable
\State $\mathcal{K}(q) \leftarrow \mathrm{DecomposeClaims}(q)$ \Comment{typed claim requirements}
\State $U \leftarrow \mathcal{K}(q)$;\; $\mathcal{A} \leftarrow \emptyset$
\State $L \leftarrow \mathrm{RetrieveLoci}(q, \mathcal{M}, \mathcal{K}(q))$
\While{$U \neq \emptyset$}
    \For{each unmet claim $k \in U$}
        \State $O_k \leftarrow \{o \in \mathcal{M} : \ell_o \in L,\; \mathrm{Cert}(m_o,r_o,t_k)=\cmark\}$
        \State Instantiate candidate assertion $a$ for $k$ from $O_k$, if possible
        \If{$a$ exists and $\exists\, o \in O_k$ s.t.\ $\mathrm{supports}(x_o,a)$}
            \State $\mathcal{A} \leftarrow \mathcal{A} \cup \{a\}$;\; $U \leftarrow U \setminus \{k\}$
        \EndIf
    \EndFor
    \If{$U = \emptyset$}
        \State \textbf{break}
    \EndIf
    \If{no feasible inspection action remains under $B$}
        \State \textbf{break}
    \EndIf
    \State $(\ell^*, r^*) \leftarrow \displaystyle\argmax_{(\ell,r):\,c(\ell,r)\le B} \frac{\sum_{k\in U} w_k\,\mathrm{rel}(\ell,k)\,p(m,r,t_k)}{c(\ell,r)}$
    \State $o^* \leftarrow \mathrm{Inspect}(\ell^*, r^*, q)$;\; $\mathcal{M} \leftarrow \mathcal{M} \cup \{o^*\}$
    \State $B \leftarrow B - c(\ell^*, r^*)$
    \If{$r^* \in \{R_2,R_3\}$}
        \State mark $o^*$ as reusable in $\mathcal{M}$
    \EndIf
\EndWhile
\State $y \leftarrow \mathrm{GenerateAnswer}(q, \mathcal{A}, U)$ \Comment{flag unresolved claims}
\State \Return $y$
\end{algorithmic}
\end{algorithm}

\subsection{Eligibility, Certification, and Cost}
\label{sec:supp_eligibility_impl}
\label{sec:calibration}

\begin{figure}[t]
\centering
\includegraphics[width=\columnwidth]{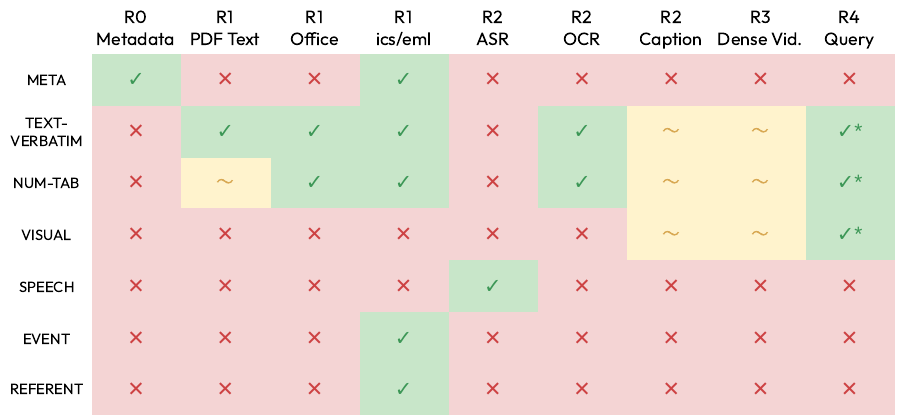}
\caption{\textbf{Certification heatmap.}
$\mathrm{Cert}(m,r,t)$ calibrated outside HippoCamp.
Green $\cmark$\,=\,eligible; green $\cmark^*$\,=\,query-scoped $R_4$ eligibility (eligible only for the prompt/query accompanying that escalation; at most $\sim$ for other queries); yellow $\sim$\,=\,indicative only; red $\times$\,=\,ineligible.
$R_3$ dense video perception remains indicative ($\sim$) everywhere.
See Table~\ref{tab:claim_mapping} for the mapping to the 13 runtime claim types.}
\label{fig:cert}
\end{figure}

\paragraph{Claim types and $\mathrm{Cert}$.}
Decomposition assigns each requirement one type from a closed set of 13 runtime claim types: \textsc{exist}, \textsc{locate}, \textsc{meta}, \textsc{text-verbatim}, \textsc{numeric-table}, \textsc{visual-attr}, \textsc{visual-compare}, \textsc{speech}, \textsc{acoustic}, \textsc{event}, \textsc{referent}, \textsc{aggregate}, and \textsc{world}.
Table~\ref{tab:claim_mapping} maps these runtime types to the 7 display groups shown in Figure~\ref{fig:cert}.
Figure~\ref{fig:cert} is the runtime matrix $\mathrm{Cert}(m,r,t)\in\{\cmark,\sim,\times\}$.
Dense query-agnostic perception ($R_3$) remains indicative ($\sim$) across all visual, text, and table claims and never achieves $\cmark$.
Query-conditioned inspection ($R_4$) achieves query-scoped eligibility ($\cmark^*$) across visual, text, and numeric-table claims for its applicable modalities \emph{only} for the prompt/query accompanying that escalation, and is treated as at most indicative ($\sim$) for any other prompt or question.
Only eligible observations ($\cmark$, or $\cmark^*$ with a matching $R_4$ escalation query) enter the support check.
In the default released configuration without an external calibration registry, neural $R_3/R_4$ producers are conservatively kept indicative in the static table and routed through advisory semantic support review after escalation, whereas loading a calibrated registry promotes exact query-contract $R_4$ cells to certified.

\begin{table}[t]
\centering\small
\caption{\textbf{Mapping between Figure~\ref{fig:cert} display groups and runtime claim types.} \textsc{aggregate} is verified via set coverage (Sec.~\ref{sec:set_details}) and \textsc{world} denotes uncertified parametric background.}
\label{tab:claim_mapping}
\setlength{\tabcolsep}{4pt}
\begin{tabular}{ll}
\toprule
Fig.~\ref{fig:cert} group & Runtime claim types \\
\midrule
\textsc{meta} & \textsc{meta} (plus \textsc{exist}, \textsc{locate} at index level) \\
\textsc{text-verbatim} & \textsc{text-verbatim} \\
\textsc{num-tab} & \textsc{numeric-table} \\
\textsc{visual} & \textsc{visual-attr}, \textsc{visual-compare} \\
\textsc{speech} & \textsc{speech} (\textsc{acoustic} remains $\sim$ under ASR) \\
\textsc{event} & \textsc{event} \\
\textsc{referent} & \textsc{referent} \\
\bottomrule
\end{tabular}
\end{table}

\paragraph{Structure-preserving parses.}
Producer $\pi$ in Eq.~\ref{eq:observation} selects the matrix column.
Native XLSX/DOCX/PPTX/CSV (and calendar/email fields) may be $\cmark$ for
numeric-table and date/time claims.
Linearized PDF text, OCR without cell geometry, and sparse captions are at
most $\sim$ for binding-sensitive types, even if the tokens appear in the
string (e.g., Fig.~\ref{fig:qualitative}).

\paragraph{Support verifier.}
\label{sec:prompt_support}
Eligibility is a table lookup applied \emph{before} the model call.
The verifier returns
supported $\in\{\mathrm{yes},\mathrm{partial},\mathrm{no}\}$,
confidence, missing detail, and escalate.
Admission requires $\mathrm{Cert}=\cmark$ and supported\,=\,yes;
otherwise the claim stays unmet and may trigger Eq. \ref{eq:escalation}.
Quoted/forwarded spans do not support author commitments unless the claim
is about the quote.

\subsection{Set Coverage and Reduction}
\label{sec:set_details}
The agent defines a candidate set using deterministic catalog and ledger constraints such as path patterns, time windows, and modality filters. Semantic filtering may remove false positives, with exclusions logged; a scope defined solely by semantic search is marked incomplete. The agent checks neighboring files, including directory siblings, overlapping time windows, and similarly named files, and flags ambiguous boundaries. It then extracts each required field at the lowest fidelity certified for its claim type and performs the requested count, mean, filter, or grouping in code. Each result is traceable to its source observation, and subject checks exclude records concerning a different entity. For profiling, hypotheses are tested against the event ledger using support counts, counterexamples, and comparisons with the base rate.

\subsection{Lifecycle Cost}
For a sequence of questions $Q$, total cost is $C(Q)=C_{\mathrm{build}}+\sum_i C_{q_i}$. \sys\ incurs a model-free build cost for R0 and R1, then pays for additional observations at query time. Reusing query-agnostic observations can reduce the cost of later questions.

\section{HippoCamp Corpus Statistics}
\label{sec:supp_dataset}

Table~\ref{tab:supp_dataset} summarizes the three HippoCamp user profiles used in our evaluation. The profiles differ in modality mix, temporal span, and question difficulty, which makes per-profile breakdowns informative for interpreting overall averages.

\begin{table}[t]
\centering\small
\caption{\textbf{HippoCamp corpus statistics by user profile.}
File counts are from the official benchmark. Question counts follow the official split.}
\label{tab:supp_dataset}
\setlength{\tabcolsep}{3.5pt}
\begin{tabular}{lrrr}
\toprule
 & Bei & Adam & Victoria \\
\midrule
Files & 875 & 344 & 711 \\
Documents & 277 & 242 & 502 \\
Images & 337 & 30 & 46 \\
Audio / video & 244 & 31 & 43 \\
Calendar / email & 17 & 41 & 120 \\
\midrule
Factual-retention Qs & 215 & 103 & 203 \\
Profiling Qs & 20 & 20 & 20 \\
Temporal span & $\sim$13.5\,yr & $\sim$7.1\,yr & $\sim$11.4\,yr \\
\bottomrule
\end{tabular}
\end{table}

HippoCamp contains 581 questions in total spanning factual retention and profiling~\cite{yang2026hippocamp}. Factual-retention questions typically draw on one or a few files; profiling questions require longitudinal synthesis across modalities and time. Adam's profile yields the highest absolute factual-retention accuracy in the main table, consistent with denser calendar/email structure and stronger native-parse coverage; Bei is the hardest profile for factual retention for \sys.

\section{Additional Memory Baselines}
\label{sec:supp_memory_baselines}

To further validate the advantage of \sys's multi-fidelity observation memory over existing memory systems, we evaluate three additional memory baselines on HippoCamp's factual-retention task. All baselines use the same Qwen3.8-27B backbone as \sys\ for a fair comparison.

\paragraph{Baselines.}
\begin{itemize}[leftmargin=*,itemsep=2pt]
\item \textbf{Mem0}~\cite{mem0}: A production-oriented memory layer that extracts key facts from interactions and stores them as short natural-language memories with metadata tags. We adapt Mem0 to ingest file content by treating each file's extracted text as a conversation turn.
\item \textbf{A-Mem}~\cite{xu2025amem}: An agentic memory system that autonomously manages memory through self-initiated actions (store, update, delete). We configure A-Mem to ingest file content and update memories as new files are processed.
\item \textbf{GAM}~\cite{yan2025gam}: A lazy memory approach that preserves raw history and constructs query-conditioned context at retrieval time, using deep research strategies to find relevant information.
\end{itemize}

\begin{table}[t]
\centering\small
\caption{\textbf{Comparison with additional memory baselines on factual retention.} All methods use Qwen3.8-27B. \sys\ outperforms all memory baselines in both File F1 and accuracy.}
\label{tab:supp_mem_baselines}
\setlength{\tabcolsep}{4pt}
\begin{tabular}{lrr}
\toprule
Method & F1$\uparrow$ & Acc$\uparrow$ \\
\midrule
Mem0~\cite{mem0}      & 31.4 & 25.7   \\
A-Mem~\cite{xu2025amem}     & 35.9 & 29.1 \\
GAM~\cite{yan2025gam}       & 38.2 & 33.5 \\
\midrule
LightMem~\cite{fang2025lightmem}  & 36.6 & 28.2  \\
SimpleMem~\cite{liu2026simplemem} & 28.3 & 20.8 \\
MemOS~\cite{memOS2025}     & 9.4  & 2.2   \\
\midrule
Memory + refinement         & 58.0 & 55.8 \\
\textbf{\sys\ (Ours)}      & \textbf{65.6} & \textbf{61.4} \\
\bottomrule
\end{tabular}
\end{table}

\paragraph{Results.}
Table~\ref{tab:supp_mem_baselines} shows the results. Among the additional baselines, GAM achieves the best performance (38.2 F1, 33.5\% Acc), which may reflect its query-conditioned context construction that dynamically assembles evidence. A-Mem outperforms Mem0 (35.9 vs.\ 31.4 F1; 29.1\% vs.\ 25.7\% accuracy), suggesting that agentic memory management provides some benefit over simple extraction. Mem0's relatively low accuracy (25.7\%) may reflect its flat memory design, which does not distinguish between fidelity levels or claim types and may store a lossy representation as if it were a complete observation.

\sys\ outperforms all memory baselines by a large margin. The key distinction is that \sys\ maintains provenance-linked observations at multiple fidelities and verifies claim-type eligibility, rather than relying on a single-fidelity memory store.

\section{Backbone Scaling Analysis}
\label{sec:supp_backbone}

The main paper reports results with Qwen3.8-27B. To assess how \sys's design generalizes across model scales, we evaluate with a smaller backbone from the same model family: Qwen3.5-9B.

\begin{table}[t]
\centering\small
\caption{\textbf{Backbone scaling on HippoCamp factual retention.} \sys{} with a smaller backbone outperforms some research baselines using larger models. ``Generic'' denotes the generic agent (no memory) with the same backbone.}
\label{tab:supp_backbone}
\setlength{\tabcolsep}{3.5pt}
\begin{tabular}{llrr}
\toprule
System & Backbone & F1$\uparrow$ & Acc$\uparrow$ \\
\midrule
\multicolumn{4}{l}{\textit{Generic agent (no memory)}} \\
Generic & Qwen3.5-9B  & 28.7 & 20.5  \\
Generic & Qwen3.8-27B & 54.2 & 53.1  \\
\midrule
\multicolumn{4}{l}{\textit{\sys{}}} \\
\sys{} & Qwen3.5-9B  & 39.8 & 29.2  \\
\sys{} & Qwen3.8-27B & \textbf{65.6} & \textbf{61.4} \\
\midrule
\multicolumn{4}{l}{\textit{Best research baselines}} \\
ReAct & Qwen3.8-27B  & 43.4 & 28.7 \\
ReAct & Gemini-2.5-flash & 26.5 & 38.7 \\
LightMem & Qwen3.8-27B & 36.6 & 28.2 \\
\bottomrule
\end{tabular}
\end{table}

\paragraph{Results.}
Table~\ref{tab:supp_backbone} summarizes the results. Several observations stand out:

\emph{(1) \sys\ with 9B still beats some research baselines.} With the Qwen3.5-9B backbone, \sys\ achieves 39.8 F1 and 29.2\% accuracy, surpassing ReAct with Qwen3.8-27B in accuracy (28.7\%) while using one-third as many backbone parameters. These results suggest that the benefits of multi-fidelity memory extend across the two evaluated model sizes.

\emph{(2) Consistent improvement from \sys's design.} At both evaluated model sizes, \sys\ improves substantially over the generic agent with the same backbone: +11.1 F1 at 9B, and +11.4 F1 at 27B. The consistent improvement across scales suggests that the benefit of claim-type eligibility and adaptive escalation is not an artifact of a particular model capacity.

\section{Additional Benchmark Evaluations}
\label{sec:supp_benchmarks}

The main paper evaluates \sys\ on HippoCamp, which covers personal file QA across multiple modalities. To test generalization, we evaluate on two additional benchmarks that probe complementary capabilities: long-document reasoning (MMLongBench-Doc) and long-video QA (VideoMME-Long).

\subsection{MMLongBench-Doc}
\label{sec:supp_mmlongbench}

MMLongBench-Doc~\cite{ma2024mmlongbench} evaluates long-document understanding with questions requiring cross-page reasoning over PDF documents. We adapt \sys\ by treating each page as a locus with R0 (page metadata), R1 (native text/table parse), R2 (page-level caption), and R4 (question-conditioned page inspection).

\begin{table}[t]
\centering\small
\caption{\textbf{Results on MMLongBench-Doc.} We report F1 and accuracy (Acc).}
\label{tab:supp_mmlongbench}
\setlength{\tabcolsep}{3.5pt}
\begin{tabular}{lrr}
\toprule
Method & F1 & Acc \\
\midrule
Direct (Qwen3.8-27B, 32K)     & 58.2  & 60.5 \\
Standard RAG                    & 59.6  & 61.4 \\
\midrule
\sys\ (R1 only, no escalation) & 53.8 & 45.2 \\
\sys\ (full)                   & \textbf{60.1} &  \textbf{63.2} \\
\bottomrule
\end{tabular}
\end{table}

\paragraph{Results.}
Table~\ref{tab:supp_mmlongbench} shows that \sys\ achieves 63.2\% overall accuracy, an improvement of 2.7 percentage points over the direct baseline. The ``R1 only'' ablation achieves 53.8 F1 and 45.2\% accuracy, indicating that source inspection improves performance beyond native parsing.

\subsection{VideoMME-Long}
\label{sec:supp_videomme}

VideoMME~\cite{videomme} evaluates video understanding across diverse domains. We use the long-video subset ($>$30 min, 900 questions) and adapt \sys\ by treating temporal segments as loci. R1 provides ASR transcripts (from VideoMME benchmark itself), R2 provides sparse captions, R3 provides dense 1-fps captions, and R4 provides question-conditioned frame inspection.

\begin{table}[t]
\centering\small
\caption{\textbf{Results on VideoMME-Long.} \sys\ outperforms the evaluated Qwen3.8-27B baselines and approaches the accuracy of WorldMM-GPT. ARES: action reasoning, TRES: temporal reasoning, ISYN: information synopsis. Avg.\ reports overall accuracy across all 900 VideoMME-Long questions.}
\label{tab:supp_videomme}
\setlength{\tabcolsep}{3.5pt}
\begin{tabular}{lrrrr}
\toprule
Method & ARES & TRES & ISYN & Avg. \\
\midrule
Qwen3.8-27B     & 62.3 & 72.1 & 79.3 & 69.5 \\

ReAct (Qwen3.8-27B)            & 65.7 & 75.0 & 77.4 & 70.1 \\
\midrule

\sys\ (full)                   & \textbf{66.7} & \textbf{84.2} & \textbf{85.9} & \textbf{74.7} \\
\midrule
\textcolor{black!60}{WorldMM-GPT\cite{yeo2026worldmm}}      & \textcolor{black!60}{--} & \textcolor{black!60}{--} & \textcolor{black!60}{--} & \textcolor{black!60}{76.6}  \\
\textcolor{black!60}{GPT-5.2 (reference)}      & \textcolor{black!60}{--} & \textcolor{black!60}{--} & \textcolor{black!60}{--} & \textcolor{black!60}{74.3}  \\
\bottomrule
\end{tabular}
\end{table}

\paragraph{Results.}
Table~\ref{tab:supp_videomme} shows that \sys\ achieves 74.7\% average accuracy on VideoMME-Long, an improvement of 4.6 percentage points over the ReAct baseline. Notably, \sys\ achieves an average accuracy 0.4 percentage points higher than GPT-5.2, despite using a 27B open-source backbone. When comparing with WorldMM~\cite{yeo2026worldmm}, a memory method specialized for long video question answering, \sys\ approaches the performance of WorldMM-GPT.

\paragraph{Takeaway across transfer benchmarks.}
Across documents and video, the same pattern appears: coarse reusable representations help retrieval, but fine-grained claims require escalation. This supports the level-of-detail gap as a general phenomenon beyond personal-file QA.

\section{Qualitative Results}
\label{sec:qualitative}

\begin{figure}[t]
    \centering
    \includegraphics[width=0.9\columnwidth]{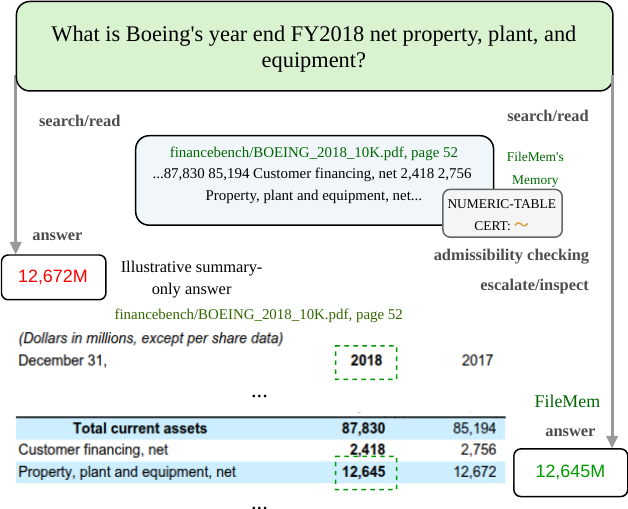}
    \caption{\textbf{Recovering table structure.}
    A flattened PDF text layer locates the relevant financial table but
    leaves column/year binding unresolved (\texttt{CERT:~$\sim$} for
    \texttt{NUMERIC-TABLE}). Query-conditioned $R_4$ inspection of the page
    image achieves query-scoped eligibility ($\cmark^*$) for this escalation
    and distinguishes the FY2018 value (\textcolor{green!50!black}{12{,}645M})
    from the adjacent FY2017 value (\textcolor{red}{12{,}672M}).}
    \label{fig:qualitative}
\end{figure}

Table~\ref{tab:qualitative_q111} and Figure~\ref{fig:qualitative}
illustrate a common challenge across visual and document questions:
retrieving the relevant source does not ensure that its current
representation preserves the detail required by a claim. In the
cross-modal image/video example (Table~\ref{tab:qualitative_q111}), the
missing detail is fine-grained visual attributes needed to compare a
character design sheet against an animated video figure; in the document
example (Figure~\ref{fig:qualitative}), it is the association between a
table value and its year. In both cases, claim-type eligibility
identifies the unresolved evidence requirement and directs further
inspection of the relevant source region.

\newcommand{\lvl}[1]{\textcolor{blue}{#1}}            
\newcommand{\tool}[1]{\texttt{\small #1}}
\newcommand{\esc}[1]{\textcolor{red!70!black}{#1}}   

\begin{table*}[t]
    \centering
    \caption{\textbf{Qualitative trace of \sys\ on cross-modal visual comparison (HippoCamp, Bei Q111).} Coarse $R_0/R_1$ retrieval locates the design sheet and video, while eligibility-driven $R_4$ inspection and claim-ledger reviews verify fine-grained visual differences before answering.}
    \label{tab:qualitative_q111}
    \footnotesize 
    \renewcommand{\arraystretch}{0.95} 
    \setlength{\tabcolsep}{2.5mm}
    \setlength{\aboverulesep}{0.25ex}
    \setlength{\belowrulesep}{0.25ex}
    \begin{tabular}{l p{0.7\linewidth}}
        \toprule
        \textbf{Question} & Does Penguin design match exactly the penguin figure in Caminandes 3? \\
        \midrule
        \textbf{Answer} & No \\
        \midrule
        \textbf{Round 1} & Decision: Plan // \tool{update\_plan} \\
        & o1 \textsc{meta}: locate the source items that contain the penguin content \\
        & o2 \textsc{visual-attr}: describe the ``Penguin'' design \\
        & o3 \textsc{visual-attr}: describe the penguin in Caminandes 3 \\
        & o4 \textsc{visual-compare}: same or different, with supporting differences \\
        \midrule
        \textbf{Round 2} & Decision: Search // Memory: \lvl{R0/R1 index} (lexical, no model call) \\
        & Search Query: \lvl{Penguin design Caminandes 3 penguin figure} \\
        & \textit{Retrieved:} \\
        & \textit{[Cartoons/Penguin\_Model\_Sheet.png]} \textit{image, 1280$\times$1280} \\
        & \textit{[Cartoons/Caminandes 3 - Blender.mp4, 22.5\,s]} \textit{(stored sparse caption) ``At center-right
          stands a small penguin with a white belly, dark grey-black back and wings, and very large dark
          heart-shaped eyes; green leaves are scattered on the snow at its feet.''} \\
        \midrule
        \textbf{Round 3} & Decision: Perceive // Memory: \lvl{Visual, R4 image query} \\
        & Query: \texttt{read(Penguin\_Model\_Sheet.png, "body colors, shape, eye style, beak, feet ...")} \\
        & \textit{Retrieved:} \\
        & \scalebox{0.82}{\filmbox{'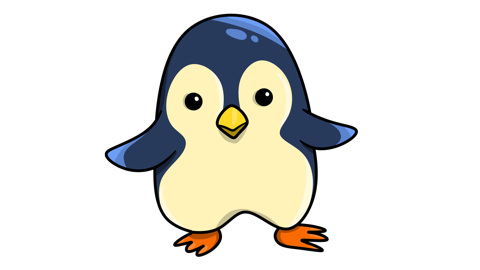'}} \\
        & \textit{``... head, back, and wings are dark navy blue ... The face and rounded belly are a pale
          cream/light yellow ... two large, solid black circular eyes with a single small white highlight dot
          ... yellow beak ... orange, three-toed feet.''} \\
        \midrule
        \textbf{Round 4} & Decision: Perceive // Memory: \lvl{Visual, R4 video query} (20--27\,s, 12 frames) \\
        & Query: \texttt{caption\_video\_query(Caminandes 3, "eye shape and color, beak, face/belly, back, feet ...")} \\
        & \textit{Retrieved:} \\
        & \scalebox{0.82}{\filmbox{'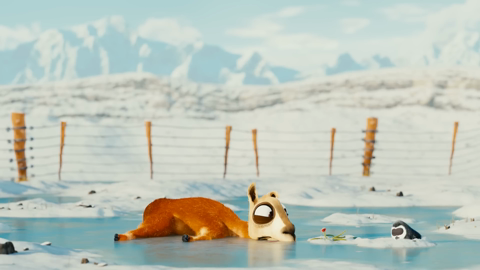'}\filmbox{'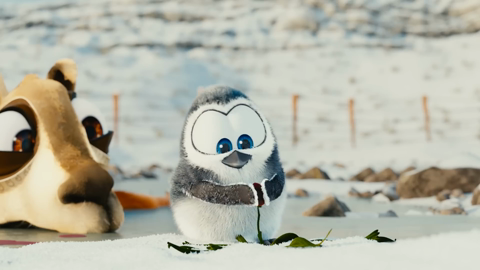'}\filmbox{'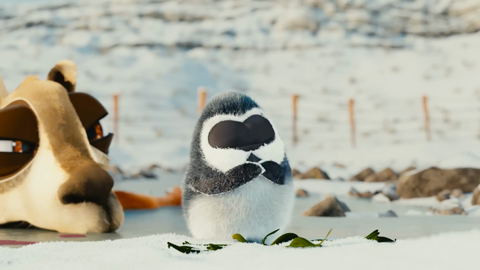'}\filmbox{'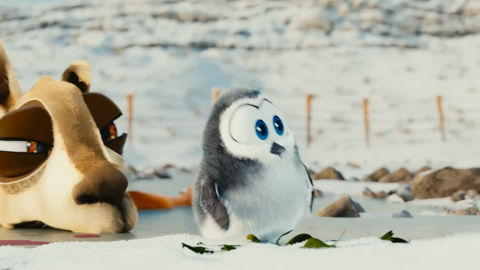'}} \\
        & \textit{[24.7\,s] ``A small baby penguin stands centered in the frame. Eyes: very large and round, with
          bright blue irises ... Beak: small, short, and pointed, dark gray to black ... Face and belly: white
          ...''} \\
        \midrule
        \textbf{Review 1} & \esc{Claim ledger: 2 claims $\rightarrow$ 1 published} (deterministic support check + semantic review) \\
        & Gap: o2/o4 visual attributes not certified. Cert-prior escalation:
          $P(\text{entail}\mid\text{vision.inspect}, \textsc{visual-attr}) = 0.50$ $\gg$
          $P(\text{entail}\mid\text{R1}, \textsc{visual-attr}) = 0.05$ \\
        & Decision: Perceive // Memory: \lvl{Visual, R4 image inspect} on the model sheet \\
        & \textit{``... Feet: orange, webbed, three-toed ... Beak: yellow, pointed, black-outlined ...''} \\
        \midrule
        \textbf{Review 2} & \esc{Claim ledger: 4 claims $\rightarrow$ 3 published} \\
        & Gap: o1 coverage of the penguin in the video. Escalation:
          $P(\text{entail}\mid\text{R1}, \textsc{meta}) = 0.90$ \\
        & Decision: Search // Memory: \lvl{R0/R1 index} (reuses a stored R2 observation) \\
        & \textit{Retrieved:} \\
        & \scalebox{0.82}{\filmbox{'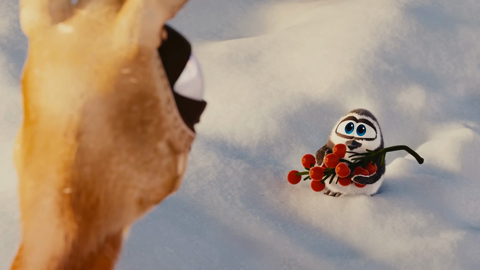'}} \\
        & \textit{[120--150\,s] ``... a small penguin chick with a white belly, dark gray back and head, and
          large blue eyes sits in the snow gripping a green stem with red berries ...''} \\
        \midrule
        \textbf{Review 3} & \esc{Claim ledger: 5 claims $\rightarrow$ 4 published}. Decision: Answer \\
        \midrule
        \textbf{Response} & \textit{Conclusion (model inference from the cited findings):} \textbf{No.} The model sheet
          penguin has a navy-blue head and back, cream face and belly, black eyes, a yellow beak and orange
          three-toed feet; the Caminandes~3 penguin has a gray crown and back, white face and belly, large blue
          eyes, a dark-gray beak and no visible feet. \\
        & \textit{Supporting findings:} 4 verified findings, each cited to an observation [2][8][11][15]. \\
        \bottomrule
    \end{tabular}
\end{table*}

\paragraph{Image and video: recovering fine-grained visual attributes.}
Table~\ref{tab:qualitative_q111} traces a HippoCamp question asking,
``Does Penguin design match exactly the penguin figure in Caminandes 3?''
\sys\ first decomposes the question into typed requirements
(\textsc{meta}, \textsc{visual-attr}, and \textsc{visual-compare}) and
searches the R0/R1 index without a model call, retrieving
\texttt{Cartoons/Penguin\_Model\_Sheet.png} and a stored sparse caption
for \texttt{Cartoons/Caminandes 3 - Blender.mp4} at 22.5\,s. Because
R0/R1 representations do not certify fine-grained \textsc{visual-attr}
claims, \sys\ escalates to R4 image and video queries on the model sheet
and the 20--27\,s video segment (12 frames). When the claim ledger flags
remaining attribute and coverage gaps, cert-prior escalation triggers an
additional R4 image inspection of the model sheet and reuses a stored R2
observation at 120--150\,s. Once 4 verified findings are published,
\sys\ concludes \textbf{No}, grounding the mismatch in specific visual
differences (navy-blue vs.\ gray head and back, cream vs.\ white face
and belly, solid black vs.\ bright blue eyes, yellow vs.\ dark-gray beak,
and orange three-toed feet vs.\ no visible feet).

\paragraph{Document: binding a value to the correct year.}
The same distinction between relevant content and sufficient evidence
arises in the FinanceBench question, ``What is Boeing's year end FY2018
net property, plant, and equipment?'' Retrieval locates page~52 of
\texttt{financebench/BOEING\_2018\_10K.pdf}, but the flattened text layer
does not preserve the alignment between annual values and column
headers. Unlike the image/video example, the missing detail is structural
rather than visual: finding the row and nearby numbers is insufficient
to determine which value belongs to FY2018. The parse is therefore only
indicative for the required \texttt{NUMERIC-TABLE} claim, leaving
eligibility unresolved (\texttt{CERT:~$\sim$}). \sys\ inspects the page image
at R4 with the claim-specific query (achieving query-scoped eligibility
$\cmark^*$ for this escalation), where the row ``Property, plant and
equipment, net'' lists 12{,}645 under 2018 and 12{,}672 under 2017
(Figure~\ref{fig:qualitative}). Content-level verification then binds
the requested year to its value, yielding 12{,}645M rather than the
adjacent prior-year figure.

Together, these examples illustrate how eligibility and support
verification work in sequence: eligibility checks whether a
representation is suitable for the required claim, inspection recovers
the missing visual or structural detail, and support verification
checks the resulting assertion against the inspected evidence.
The question-conditioned R4 outputs retain their prompt and source
provenance and are not reused as general-purpose memory in these
experiments.

\end{document}